\pdfoutput=1
\documentclass[10pt,twocolumn,letterpaper]{article}
\usepackage[T1]{fontenc}
\usepackage{newtxtext}
\usepackage[margin=0.75in,columnsep=0.25in]{geometry}
\usepackage[numbers,sort&compress]{natbib}

\usepackage{hyperref}
\hypersetup{colorlinks=true,linkcolor=black,citecolor=black,urlcolor=black}
\usepackage{titlesec}

\usepackage{caption}
\usepackage{tabularx}
\usepackage{multirow}   
\usepackage{array}
\usepackage{longtable}
\usepackage{booktabs}

\usepackage{float}
\usepackage{placeins}
\renewcommand{\arraystretch}{1.28}

\usepackage{graphicx}
\usepackage{xcolor}

\usepackage{fvextra}

\usepackage{amsmath}
\usepackage{amssymb}
\makeatletter
\@ifundefined{XeTeXrevision}{\@ifundefined{directlua}{%
\usepackage{newunicodechar}%
\let\hhtx@nuc\newunicodechar
\def\newunicodechar#1#2{\ifcsname u8:\detokenize{#1}\endcsname\else\hhtx@nuc{#1}{#2}\fi}%
\newunicodechar{∈}{\ensuremath{\in}}\newunicodechar{∉}{\ensuremath{\notin}}%
\newunicodechar{≤}{\ensuremath{\leq}}\newunicodechar{≥}{\ensuremath{\geq}}%
\newunicodechar{≠}{\ensuremath{\neq}}\newunicodechar{≈}{\ensuremath{\approx}}%
\newunicodechar{×}{\ensuremath{\times}}\newunicodechar{±}{\ensuremath{\pm}}%
\newunicodechar{−}{\ensuremath{-}}\newunicodechar{∼}{\ensuremath{\sim}}%
\newunicodechar{∝}{\ensuremath{\propto}}\newunicodechar{∞}{\ensuremath{\infty}}%
\newunicodechar{∑}{\ensuremath{\sum}}\newunicodechar{√}{\ensuremath{\surd}}%
\newunicodechar{→}{\ensuremath{\rightarrow}}\newunicodechar{·}{\ensuremath{\cdot}}%
\newunicodechar{α}{\ensuremath{\alpha}}\newunicodechar{β}{\ensuremath{\beta}}%
\newunicodechar{γ}{\ensuremath{\gamma}}\newunicodechar{δ}{\ensuremath{\delta}}%
\newunicodechar{ε}{\ensuremath{\epsilon}}\newunicodechar{θ}{\ensuremath{\theta}}%
\newunicodechar{κ}{\ensuremath{\kappa}}\newunicodechar{λ}{\ensuremath{\lambda}}%
\newunicodechar{μ}{\ensuremath{\mu}}\newunicodechar{π}{\ensuremath{\pi}}%
\newunicodechar{ρ}{\ensuremath{\rho}}\newunicodechar{σ}{\ensuremath{\sigma}}%
\newunicodechar{τ}{\ensuremath{\tau}}\newunicodechar{φ}{\ensuremath{\phi}}%
\newunicodechar{ω}{\ensuremath{\omega}}\newunicodechar{Δ}{\ensuremath{\Delta}}%
\newunicodechar{Σ}{\ensuremath{\Sigma}}\newunicodechar{Φ}{\ensuremath{\Phi}}%
\newunicodechar{Ω}{\ensuremath{\Omega}}\newunicodechar{…}{\ldots}%
\let\newunicodechar\hhtx@nuc
}{}}{}
\makeatother

\usepackage{microtype}
\makeatletter
\@ifpackageloaded{hyperref}{%
  \hypersetup{%
    colorlinks=true,%
    linkcolor={black!75!blue},%
    citecolor={black!70!green},%
    urlcolor={black!60!blue},%
    breaklinks=true%
  }%
}{}
\makeatother

\providecommand{\htmlcenterskip}{4pt}

\providecommand{\Description}[2][]{}

\usepackage{xurl}

\usepackage{newtxmath}

\titleformat{\section}{\normalfont\large\bfseries}{\thesection}{0.6em}{}
\titleformat{\subsection}{\normalfont\normalsize\bfseries}{\thesubsection}{0.5em}{}
\titlespacing*{\section}{0pt}{12pt plus 4pt minus 4pt}{6pt plus 2pt minus 2pt}
\titlespacing*{\subsection}{0pt}{8pt plus 4pt minus 4pt}{2pt plus 2pt minus 1pt}

\title{\Large\bfseries Too Small to Recognize? Identifying Tiny Faces by Fusing Weak Evidence}
\author{Yehudit Aperstein\\{\normalsize Afeka College of Engineering, Tel Aviv, Israel}\and Alexander Apartsin\\{\normalsize Holon Institute of Technology, Holon, Israel}}
\date{}

\begin{document}
\makeatletter
\twocolumn[{%
\vspace*{-1.5\baselineskip}
\@maketitle
\vspace{-1.2\baselineskip}
\noindent\begin{minipage}{\textwidth}
\small\noindent\textbf{Abstract.} Face recognition systems often set a minimum face size and reject smaller faces. Yet the only image of a person may be a blurry face about 20 pixels wide, and some of these images can still be salvaged. Two remedies are common: restore the small face with deep-learning super-resolution, unguided or guided by an enrolled photo, or match it against blurred copies of the enrolled photos. We show that neither is reliable alone. Unguided restoration and blurred copies each find fewer people than direct matching on most of our eight test sets, and a guide photo can make strangers look enrolled. But they make different mistakes, so we fuse them. Our method combines unguided restoration and blurred copies with direct matching, a correction for enrolled photos that resemble every blurry face, and a published rule that compares many versions of the face. A small model adds up their scores, trusting a part more when its first candidate stands out. The matchers and the restoration network stay unchanged, and one clear photo per person is enough. With 1\% of strangers wrongly accepted, fusion raises correct identification of faces degraded to 24 pixels from 22\% to 50\% on personal album photos and from 20\% to 32\% on YouTube Faces, averaged over three matchers. The published rule reaches 38\% and 24\% in its best form. Fusion is ahead of it on all eight sets, including real surveillance images, even when trained only on other datasets. We release an open toolkit.

\end{minipage}
\vspace{1.2\baselineskip}
}]
\makeatother
\thispagestyle{plain}
{\renewcommand{\thefootnote}{}\footnotetext{This work has been submitted to the IEEE for possible publication. Copyright may be transferred without notice, after which this version may no longer be accessible.}}

\section{Introduction}\label{introduction}

Face recognition systems often set a minimum face size: published values include 36 px to detect a face \cite{azureFace}, and 40 px \cite{briefcam} and 50 px \cite{awsFace} to recognize one. Smaller faces are rejected. Investigators, however, cannot choose their images. A camera may have caught a person once, from far away, leaving a blurry face about 20 pixels wide. When it is the only image, the useful question is whether some such faces can still be identified while false matches stay rare.

Two remedies are common. One restores the small face with deep-learning super-resolution, either from the face alone or guided by a photo of the person. The other makes the clear enrolled photo as blurry as the small face and compares like with like. Both have mostly been studied with the right person always enrolled, where it is enough to rank that person first. In a real search most faces belong to strangers, and the system must also reject them.

With strangers present, neither remedy is reliable alone. A restored face matched alone finds clearly fewer people than direct matching on six of our eight test sets, and blurred copies alone on seven. A guide adds a risk of its own: on surveillance images, 76\% of strangers are accepted, at the threshold set before restoration, as the person whose photo guided it.

The remedies fail on different faces, though. Of the people found by either of the two alone, only 12 to 50\% are found by both, and together they find 8 to 60\% of the people whom direct matching misses. This calls for combining them. To combine well, each score must first be corrected for photos that resemble every blurry face, and the trust in each part should depend on the face at hand: a part that is right for one face is noise for the next.

The setting is open-set identification. The false positive identification rate (FPIR) is the share of strangers wrongly accepted, as anyone enrolled, and the true positive identification rate (TPIR) is the share of enrolled people's probes identified. The contributions are:
\begin{enumerate}
\item \textbf{A fusion method for very small faces.} It combines direct matching, score correction, blurred copies, one unguided restoration and a published multi-version rule, with trust judged for each face by a small model. The matchers and the restorer stay unchanged, and one clear photo per person is enough (Section 5).
\item \textbf{Evidence that corrected, complementary parts carry the gain.} On eight sets of probes from five data sets, with three matchers, fusion finds 5.5 to 31.8 points more people than direct matching at the same FPIR. It is ahead of the closest published method on all eight, clearly on seven even when its weights are learned again in every resample, and it also helps a matcher trained for small faces (Section 6).
\item \textbf{A control for guided restoration,} which can turn strangers into false matches (Section 4).
\end{enumerate}

\section{Related work}\label{related-work}

\textbf{2.1 Low-resolution recognition and open-set evaluation.} Recognition degrades as the face
shrinks, most strongly in one-to-many identification \cite{ref1}. TinyFace \cite{ref8} provides native
sub-20-pixel crops, the QMUL surveillance challenge \cite{ref9} defines the open-set watchlist protocol
we adopt.
SCface \cite{scface} and IJB-S \cite{ijbs} pair surveillance probes with high-resolution enrollment
photographs. Training-side remedies learn resolution-robust or quality-aware features \cite{ref10}; they change the matcher, which stays frozen here. Another route keeps the matcher frozen and adapts the features of the probe with a fitted map \cite{queryAdapt}. Open-set
identification is scored by TPIR at a fixed FPIR \cite{ref9}.

\textbf{2.2 Face restoration and recognition.} Blind restorers reconstruct a plausible sharp face from
a learned facial prior (GFPGAN \cite{ref2}, CodeFormer \cite{ref3}), from general blind super-resolution
(Real-ESRGAN \cite{ref11}), or in one diffusion step (OSDFace
\cite{ref34}); the field is surveyed in \cite{ref5}. Reference-guided restorers condition on identity
images: exemplar warping (ASFFNet \cite{asffnet}), component dictionaries (DMDNet \cite{dmdnet}), latent
diffusion (ReF-LDM \cite{ref4}) and identity embeddings (RestorerID \cite{ref29}, IConFace \cite{ref14},
FaceMe \cite{ref15}). When the reference shows another person, FaceMe depends on it more as the input degrades \cite{ref15}. We measure what the transfer of the reference's identity does to the recognition decision when the search itself
chooses the reference (Table S66). Restorers are built for recognition by training them with a recognizer's identity loss
\cite{ref6} or jointly with the matcher \cite{tbSuprear}, \cite{restoreMatters}, a trained branch can add the restored face to a frozen matcher \cite{faceAdapter}, and a frozen matcher gains from restorations
under matched synthetic degradation \cite{ref7}. Under frozen matchers
and real low resolution, restoring the probe alone brings little: the surveillance challenge finds super-resolution
neutral to slightly harmful \cite{ref9}, forensic analysis finds modern restoration raises the
log-likelihood-ratio cost \cite{ref16}, a learned front-end does not beat the aligned low-resolution
probe \cite{ref17}, and recent benchmarks find state-of-the-art face super-resolution adds little or
loses accuracy on tiny faces \cite{ijcbDosi}, \cite{fgMerino}. None of these studies measures how often restoration makes a non-enrolled
person match a specific enrolled identity.

\textbf{2.3 Generated identity and false acceptance.} Generative upsampling maps one low-resolution face
to many sharp, different identities \cite{ref18}, \cite{fgEnum}. Face morphs transfer identity on purpose \cite{ref19}.

\textbf{2.4 Matching across resolutions, score correction and decoys.} Enrolled photos can be reduced to the size of the probe \cite{galMatch} or degraded to resemble it, with the closest of many degraded versions deciding \cite{mim}, \cite{degsr}; these studies assume that the person is enrolled. A later study compares such copies, super-resolved probes and both together on SCface and drone video \cite{degsr}. Correcting the scores of each enrolled model with samples of other people, known as Z-norm, comes from speaker verification \cite{cohortNorm}. In verification on SCface with an earlier matcher it hardly changed the error, while normalizing the scores of each probe (T-norm) cut it from 29.8\% to 22.0\% \cite{wallace}. With current face matchers Z-norm has been studied for fairness between groups \cite{linghu}. In the FRVT 2002 data, normalizing the scores of each clear probe over background photos improved open-set identification \cite{nistNorm}; here each enrolled photo is normalized over blurry faces. That some people match others too easily is known in face data as the biometric menagerie \cite{menagerie}, and in image retrieval as hubness, which Querybank Normalisation corrects with a bank of queries \cite{querybank}. The extreme value machine turns distances to each enrolled person into probabilities that beat verification-like scores in open-set face identification \cite{evmFace}. Watch-list screening from one enrolled photo per person has used faces of unknown people from the cameras before, to train a classifier for each person \cite{watchSVM} or to synthesize enrolled faces under the conditions of the camera \cite{domainSynth}; we use such faces only to correct scores. Matchers can also be trained for low resolution \cite{petalface}, \cite{facemoe} or for open-set search \cite{openSet}; here they stay unchanged. A patented matcher rejects a single probe that lies closer to a decoy face than to its gallery match,
with preset thresholds \cite{decoyPatent}, and
target-decoy search estimates false identifications in proteomics \cite{targetDecoy}. Whether a probe's person is enrolled has also been predicted without a score threshold, from the agreement of several matchers on the top candidate \cite{rankConsensus} or from further enrolled photos of that candidate \cite{inOut}; here each person has one photo. Here the decoys pass
through the choice of the candidate and the restoration itself, the step that can create false matches.

\textbf{2.5 Fusion of scores.} Adding normalized scores is a standard way to combine biometric evidence \cite{scoreNorm}. Weights can also depend on the single probe: by the gap between the top score and the next ones \cite{alamRank}, by the shape of the sorted scores \cite{zhengLate}, or by a learned estimate of quality \cite{qmeFusion}; a trained agent can also choose which models to run for each probe \cite{fusionAgent}. Both were tested in open-set search over several body and face models. Extreme value theory can put scores on a common scale \cite{wScore}, and ranks and scores together can predict when an identification is wrong \cite{marascoErr}. These methods combine different traits or models. Here a single matcher reads one small face in several ways, and the question is how far each way can be trusted for this face. For small faces, the published rule closest to ours adds the scores of super-resolved probes and degraded copies with fixed weights, and was tested with the right person always enrolled \cite{mim}. We use it both as a part and as the main comparison, and we test the weights of \cite{alamRank} and \cite{zhengLate} on the same parts. Poor probes can also be compared with clear photos through the order in which both rank a fixed set of other people \cite{rankList}, and a matcher can be trained to push poor faces away from the cluster of unrecognizable ones \cite{recogIndex}; the first has been tested in verification, the second changes the matcher.

\section{Problem and protocol}\label{problem-and-protocol}

\textbf{The decision.} A watchlist holds one high-resolution photo of each enrolled person. For each probe, the system
takes the most similar enrolled person, the top candidate, and accepts the match if the score reaches a threshold.
Otherwise it rejects the probe.

\textbf{Restoration before matching.} Blind restoration uses the probe alone. Guided restoration also needs a photo of
the person \cite{ref4}, \cite{ref14}, \cite{ref15}, and in a search the only identities on offer are the candidates. The guide is therefore the top candidate's
photo, and the restored probe is matched against the same watchlist. A restoration step placed in front of a deployed matcher inherits its threshold, and this is the case we
measure first.

\textbf{Data.} YouTube Faces \cite{ref20} supplies the experiments with controlled face sizes. SCface \cite{scface} supplies
native surveillance probes matched against mugshots. Its watchlists are short, 43 to 65 people, and its faces are larger, with 10 to 30 px between the eyes against about 7.5 px in a 24 px face. Section 6 uses its 650 images at 4.2 m, the largest distance, where the face is about 32 px wide. The 130 people take turns as enrolled people, strangers and decoys in three lists, and results are given at 5\% FPIR. Its released camera images are narrower than its mugshots, so we widen them all by one factor, 1.146, taken from the landmarks alone, to about 37 px, and cut the gallery photos from the full-frame mugshots. Labeled Faces in the Wild \cite{lfw} supplies decoys from another source (Table S59). The enrolled photos of TinyFace \cite{ref8} are as small as its probes, so it does not fit this task; there blind restoration alone lowers TPIR from 61.8\% to 48.8\% (Table S69). ChokePoint \cite{ref21} appears only in the supplement. The main panel enrolls 400 people from YouTube Faces, with 394 enrolled probes
and 799 strangers. A probe comes from a different video than the gallery photo where the
person has one; 135 of the 394 probes belong to people with a single video and come from the video of their gallery photo.

The \emph{different-video test}, used in Section 6, has no such probes. Four watchlists enroll 400 people each, drawn from the people with two or more videos, and
every enrolled probe comes from a different video than the gallery photo and the guide. There are 2,833 enrolled probes (1,559 distinct frames of 885 people) and 3,192 stranger probes of 1,459 people. Intervals resample people over all watchlists together.

PIPA \cite{pipa}, \cite{pipaOh} holds photos from personal Flickr albums, so most of its people are not public figures. Four watchlists of 400 people, with 4,589 enrolled and 3,196 stranger probes of 1,818 people in all, repeat the test at 24 px with the same degradation and one enrolled photo per person. About 90\% of the enrolled probes come from the album of the enrolled photo, which makes them easier.

Color FERET \cite{feret1}, \cite{feret2} holds studio portraits. Two watchlists of 350 people each, with no enrolled person in both, use one frontal photo per person. The 1,075 enrolled and 871 stranger probes, of 621 people, are other frontal photos, among them photos taken on later days, reduced to 24 px with the same degradation. Each watchlist has 200 decoys. One percent of its strangers is about two probes per watchlist and half, so its main level is 5\% FPIR.

CVBL-CCTV-Face \cite{cctvFace} gives an additional test on native camera faces: 1,547 pictures of 50 by 50 px, with faces about 35 px wide, of 80 people. Ten lists enroll 40 of them, and 47 people without such pictures, with 47 decoys and the other 40 people as strangers; results are given at 5\% FPIR. A second test shrinks 3,476 faces of 174 people to 24 px. People whose camera pictures and clear photo show different faces are left out, three and nine.

\textbf{Face sizes.} Face size is the side of the aligned face crop. Probes
are reduced to 8 to 48 px in two ways: bicubic resizing, where resolution is the only variable, and realistic
degradation \cite{ref2} with a blur of 0.6 px, noise with a standard deviation of 8 of 255, and JPEG quality 60. YouTube Faces are aligned before they are reduced, and SCface faces
are aligned with the landmarks supplied with the data, so detection and alignment errors are not included.

\textbf{Matchers and restorers.} Four frozen public matchers are used: ArcFace (R50) \cite{ref22}, AdaFace \cite{ref30}, designed for low-quality faces, as a network (IR-101) and as a transformer, and MagFace (R100) \cite{ref23}. ArcFace chooses the guide unless a table says otherwise or a result is marked
AdaFace, where AdaFace both chooses the guide and scores the match; in the SCface results of Section 4 ArcFace always chooses it. The four guided restorers are ReF-LDM, RestorerID, ASFFNet512 and DMDNet. The
four blind restorers are GFPGAN, CodeFormer, Real-ESRGAN and OSDFace. The fusion uses OSDFace, and the matchers ArcFace, AdaFace and the AdaFace transformer.
In the different-video test, on PIPA, FERET and SCface the guide is the gallery photo itself, so one photo per person is enough; Table S55 uses a second photo. In the other YouTube Faces experiments the guide is a
second photo, another frame of the gallery photo's video, unless stated. Table S68 and Section D of the supplement give the degradation settings, seeds and exclusions.

\textbf{Metrics.} The 1\% FPIR threshold is the score that 1\% of the strangers reach (8 of 799). A \emph{manufactured match} is a
stranger whose restored face is accepted as its guide at the threshold set on the unrestored probes. Intervals are 95\% bootstrap intervals over people (coverage simulated in Tables S64 and S93). A gain at equal false identifications gives both scores thresholds that accept the same number of strangers.

\section{Neither remedy is reliable alone}\label{reference-guided-restoration-manufactures-matches}

\textbf{Restoration without a guide, and blurred copies.} The first rows of Table 1 use one part at a time. The restored probe alone finds fewer people than direct matching on all eight sets, clearly so on six. Blurred copies alone, even with corrected scores, fall behind clearly on seven. Only the score correction helps everywhere, by 3.0 to 11.7 points (Table S92). With strangers present, ranking the right person first is not enough: the right person must also score higher than almost every stranger does with anyone.

Figure 1 shows faces that one way of reading gets wrong and the fusion gets right.

\begin{figure}[!t]
\centering
\includegraphics[width=\linewidth]{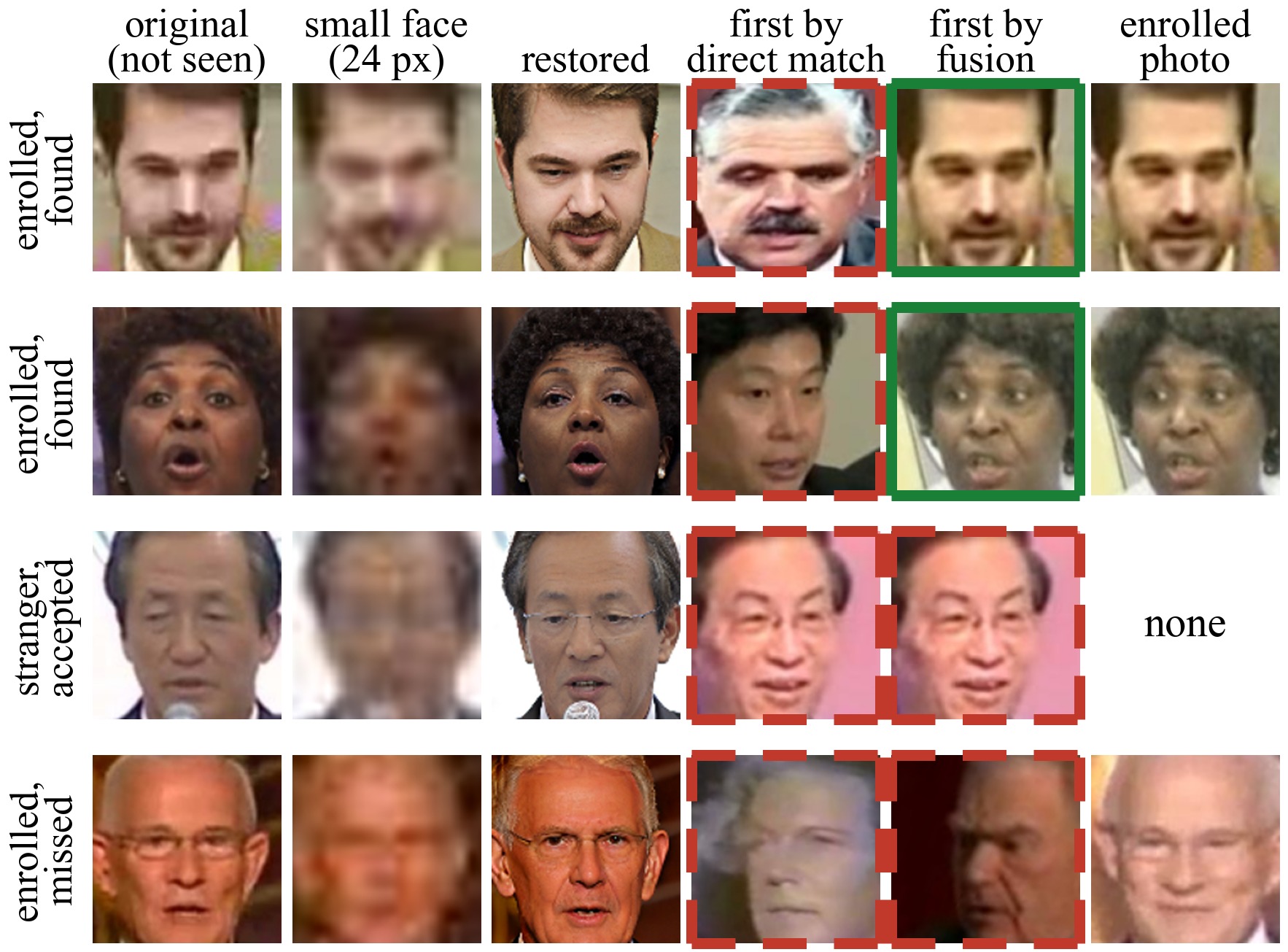}
\caption{Figure 1. Real cases at 1\% FPIR (YouTube Faces at 24 px, ArcFace). Each row shows the original frame, which the system never sees, the small face, its restoration, the enrolled photos that direct matching and the fusion put first, and the right person's enrolled photo. Solid green frame: right person; dashed red frame: wrong person. In the first two rows the fusion accepts the right person. In the third it accepts a stranger. In the last, no part has the right person among its first three names. Rows chosen to illustrate.}
\end{figure}

\textbf{Restoration with a guide makes false matches.} Restoring a probe toward its top candidate transfers the candidate's identity onto it. On SCface, with ReF-LDM guided by the top candidate's mugshot, 75.7\% [71.4, 78.0] of the stranger probes are then accepted as that candidate at the 1\% threshold of the unrestored score, against 1.8\% [1.2, 2.3] with OSDFace, which uses no guide (Table S51). This is a severe case, since the face is then matched with the same mugshot. On YouTube Faces under realistic degradation the rate is 7.8 to 11.8 times the 1\% target at 24, 32 and 48 px (Table S32). The effect appears with all four guided restorers and with AdaFace (Table S31).

\textbf{Decoys measure and control this risk.} Each probe is restored twice: toward its best candidate and toward its best \emph{decoy}, a person known to be absent. Every decoy match is false by construction, so the score that 1\% of the probes reach there serves as the threshold. We call this control \emph{GuideCheck}. It brings the false matches of the restored score back to 1.0\% on SCface and to 0.8\% to 1.1\% on YouTube Faces (Tables S50 and S51). Added to the unrestored score, the guided score then raises TPIR on YouTube Faces at 24 px, at equal false identifications, from 18.0\% to 24.3\% with ArcFace (Table S54). In the fixed sum the best guided restorer is nowhere clearly better than OSDFace (Table S15). The fusion therefore uses no guide.

\section{The fusion method}\label{guidecheck}

Figure 2 shows the method. It reads the small face in several ways, collects the names (enrolled people) that each way puts forward, and scores every name once, with all evidence. We call the ways of reading \emph{parts}.

\begin{figure*}[t]
\centering
\includegraphics[width=0.86\textwidth]{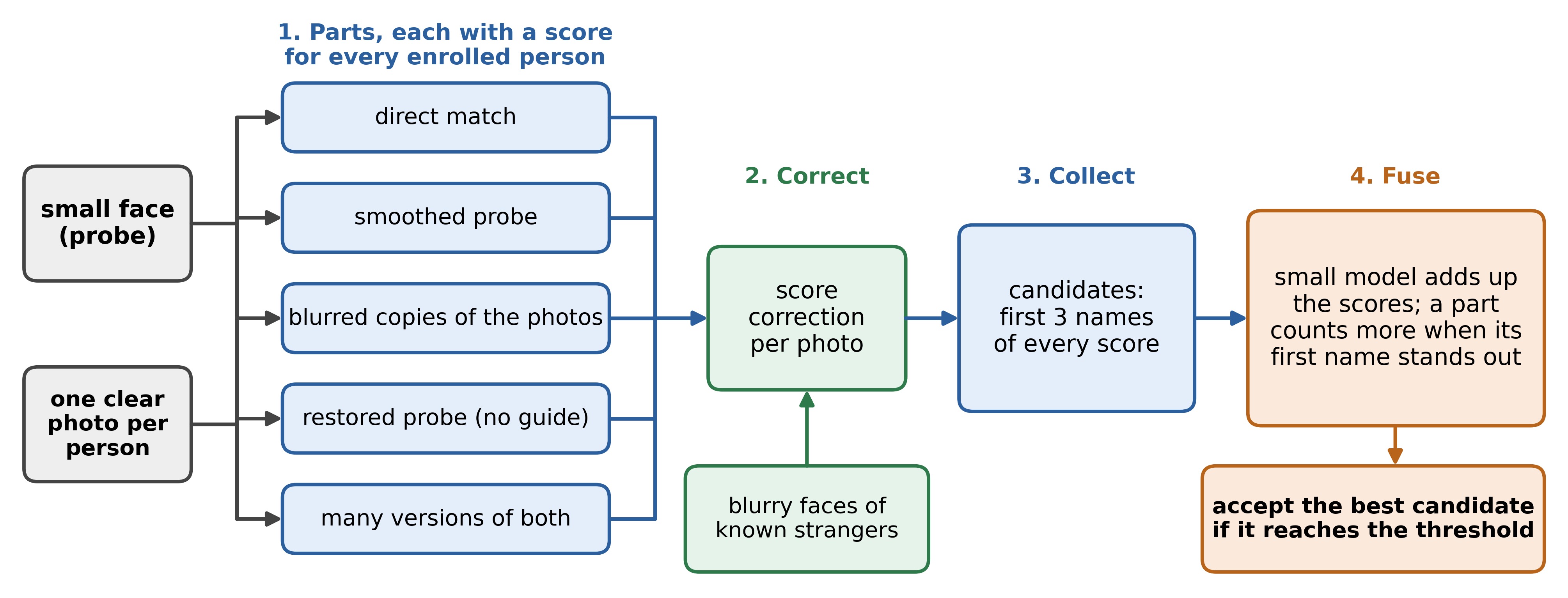}
\caption{Figure 2. The fusion. Each part compares the small face with every enrolled photo in its own way. Scores are corrected for photos that attract every blurry face. The first three names of every score are the candidates. A small model adds up the scores of each candidate and gives a part more weight when its own first name stands out. ``Many versions of both'' is the published rule \cite{mim} without restoration. The direct, restored and many-version scores enter both with and without the correction. Decoys, which put the scores on one scale, are not drawn.}
\end{figure*}

\textbf{Parts.} (1) The \emph{direct} score is the cosine similarity between the probe and the clear photo. (2) The \emph{smoothed probe} is the probe after a Gaussian blur of 0.8 px, which removes the fine grain of a camera image. (3) \emph{Blurred copies}: each clear photo is degraded in eight ways drawn at random and the same for all photos, to 12 to 48 px with random blur, noise and compression and often motion blur. The degradation of the probe is not used (ranges in Table S27). The score is the mean over the copies, corrected and scaled as below in two sets of four and then averaged. It is computed for the probe and for the smoothed probe. (4) The \emph{restored probe}: one pass of OSDFace \cite{ref34}, which sees only the probe, so one restored face serves all comparisons. (5) \emph{Many versions of both}: the rule of \cite{mim} without its network. The probe is used in 16 versions, sharp to slightly blurred, each scored by the closest of the photo and 32 degraded versions of it.

\textbf{Score correction.} Some enrolled photos score high with every blurry face. For each photo we take its scores with blurry faces of people who are not enrolled, leaving out the probe's own person, and subtract their mean and divide by their standard deviation. This is Z-norm, computed for each photo. It is applied to every part. The direct, restored and many-version scores are also kept without it, which gives nine scores $s_v$ per enrolled person. Each is put on a common scale with \emph{decoys}, photos of people who are neither enrolled nor among the probes: we subtract the mean, and divide by the standard deviation, of the highest score that a probe reaches with any decoy.

\textbf{Candidates.} The candidates of a probe are the first three names of every score. A person whom direct matching ranks low can thus still be found.

\textbf{Trust for this face.} For each score $v$, let $m_v$ be the lead of its first name: the top score minus the mean of names 2 to 10. A large lead means that the score separates one person from the rest on this face. For a candidate $j$, let $\ell_v(j)$ be its own lead over names 2 to 10, $t_v(j)$ be 1 if $v$ ranks it first, and $n(j)=\sum_v t_v(j)$ the number of scores that do. The fused score is
\begin{equation*}
F(j)=\sum_v \big[(w_v+a_v m_v)\,s_v(j)+b_v\,\ell_v(j)+c_v\,t_v(j)\big]+d\,n(j)+e .
\end{equation*}
The weight $w_v+a_v m_v$ of a score thus depends on the face. The term $d\,n(j)$ adds no freedom to the sum; it lets the penalty below treat a vote by any score as one shared effect. The candidate with the highest $F$ is accepted if it reaches the threshold.

\textbf{Learning.} The weights come from a logistic regression with a small ridge penalty (strength 1) on standardized inputs. It learns to tell the right name from the wrong ones, among the candidates of probes of known people, enrolled and strangers. There are 38 weights, the same form and settings on every set, one matcher at a time (Tables S88 and S89). With seven scores there are 30: small clean photos are not smoothed, and the damaged faces of Section 6 are read without the published rule. More complex forms, such as decision trees or rules that switch parts on and off, did not find more people (Table S90).

\textbf{Cost.} A probe needs one restoration and 18 runs of the matcher, and an enrolled photo 41 runs, once.

\section{Results}\label{comparison}

\textbf{Design.} All methods see the same probes, photos, decoys and strangers, and each gets its own threshold on labelled strangers. The people are split into halves five times; the fusion learns on one half and is scored on the other, in both directions, and every other method is scored on the same halves. In a second form the fusion learns only on other data sets, leaving out every set that shares people with the test. The correction uses the other strangers among the probes, never the probe's own person. Each watchlist has its own threshold, set on 108 to 470 stranger probes of one half, of which 4 to 23 are accepted (Table S88). On PIPA and YouTube Faces strangers and decoys with a cosine of at least 0.6 to an enrolled person, between clear photos, are left out, which lowers the FPIR of every method somewhat. \emph{Clear} means that the 95\% interval of a comparison excludes zero. In simulated studies with ArcFace and fixed weights, such intervals hold the true gain of the fusion in 92 to 97\% of cases, and on small clean PIPA, where they tend to lie too low, in 87 to 90\% (Table S93). Three settings were chosen on part of these data: the restorer on PIPA and YouTube Faces at 24 px, the parts of the fixed sum on FERET, and the strength of the smoothing on SCface. CVBL-CCTV and small clean PIPA took no part in them.

\begin{table*}[t]
\centering
\small\setlength{\tabcolsep}{3pt}%
\caption{Table 1. Enrolled probes identified (TPIR, \%) at 1\% FPIR on PIPA at 24 px and YouTube Faces and at 5\% FPIR on the other sets, each method at its own threshold in each watchlist. Mean of three matchers; all methods on the same held-out halves of the people. Fixed sum: corrected, blurred-copy and restored scores. Small clean PIPA faces are not smoothed; there both rows of the fixed sum are the same. Bold: highest in the column. Each matcher: Table S79.}
\begin{tabularx}{\textwidth}{>{\hsize=3.1\hsize\raggedright\arraybackslash}X *{8}{>{\hsize=0.7375\hsize\centering\arraybackslash}X}}
\toprule
method & PIPA, 24~px & YouTube, 24~px & YouTube, 20~px & FERET, 24~px & SCface & CVBL-CCTV & CVBL-CCTV, 24~px & PIPA, small clean \\
\midrule
\multicolumn{9}{l}{\itshape One part alone} \\
\quad direct match & 22.1 & 19.6 & 9.9 & 53.7 & 81.3 & 54.0 & 58.5 & 55.7 \\
\quad restored probe, no guide & 14.9 & 13.4 & 8.2 & 34.0 & 64.3 & 53.2 & 45.3 & 49.5 \\
\quad blurred copies, corrected & 13.5 & 8.5 & 6.4 & 49.8 & 64.1 & 22.7 & 26.3 & 9.8 \\
\quad corrected direct score & 33.7 & 24.3 & 13.9 & 57.1 & 85.0 & 60.9 & 61.5 & 59.7 \\
\multicolumn{9}{l}{\itshape Existing ways to combine} \\
\quad rule of \cite{mim}, no network, with OSDFace & 37.5 & 24.4 & 15.9 & 79.4 & 95.6 & 58.9 & 50.9 & 49.1 \\
\quad the same, with our correction & 42.3 & 25.7 & 17.2 & 79.9 & 95.4 & 61.8 & 55.2 & 51.3 \\
\quad fixed sum & 42.9 & 28.2 & 19.5 & 75.4 & 93.9 & 66.0 & 64.9 & 57.1 \\
\quad fixed sum, smoothed probe & 44.8 & 28.1 & 19.0 & 78.3 & 96.3 & 66.2 & 58.1 & 57.1 \\
\quad all parts, equal sum & 45.7 & 31.1 & 22.4 & 81.0 & 97.2 & 68.5 & 65.8 & 58.1 \\
\quad all parts, weights per probe \cite{alamRank} & 42.7 & 29.4 & 21.1 & 81.7 & 96.9 & 68.1 & 65.9 & 59.5 \\
\quad all parts, weights per probe \cite{zhengLate} & 45.8 & 31.4 & 22.4 & 82.2 & 97.3 & 68.6 & 66.0 & 58.7 \\
\multicolumn{9}{l}{\itshape Proposed} \\
\quad fusion, learned on other data sets & 48.0 & 31.2 & 21.5 & 82.1 & 97.3 & 71.5 & 68.0 & 59.7 \\
\quad \textbf{fusion} & \textbf{49.5} & \textbf{31.6} & \textbf{23.4} & \textbf{85.6} & \textbf{98.1} & \textbf{72.0} & \textbf{69.7} & \textbf{61.2} \\
\bottomrule
\end{tabularx}
\end{table*}

\subsection{Fusion finds more people at the same false match rate}

\begin{table}[t]
\centering
\scriptsize\setlength{\tabcolsep}{1pt}\renewcommand{\arraystretch}{1.15}%
\caption{Table 2. Gain of the fusion in points of TPIR, mean of three matchers, at the FPIR of Table 1, with 95\% intervals from 400 resamples of people. Bold: interval above zero. Fixed sum: the better of its two forms in each set, chosen after the fact. Last column: the fusion learned only on other data sets. Last row: PIPA, YouTube Faces, FERET, SCface and CVBL-CCTV weigh the same.}
\begin{tabularx}{\linewidth}{>{\hsize=0.76\hsize\raggedright\arraybackslash}X *{4}{>{\hsize=1.06\hsize\centering\arraybackslash}X}}
\toprule
set & over direct match & over fixed sum & over published rule & learned elsewhere, over published \\
\midrule
PIPA & \textbf{+27.4} {\fontsize{6.3}{7}\selectfont [24.1, 29.8]} & \textbf{+4.7} {\fontsize{6.3}{7}\selectfont [3.1, 7.1]} & \textbf{+12.0} {\fontsize{6.3}{7}\selectfont [9.1, 17.8]} & \textbf{+10.6} {\fontsize{6.3}{7}\selectfont [7.9, 15.2]} \\
YouTube, 24 & \textbf{+12.0} {\fontsize{6.3}{7}\selectfont [9.0, 14.3]} & \textbf{+3.3} {\fontsize{6.3}{7}\selectfont [1.6, 4.4]} & \textbf{+7.2} {\fontsize{6.3}{7}\selectfont [4.5, 9.4]} & \textbf{+6.8} {\fontsize{6.3}{7}\selectfont [3.8, 8.5]} \\
YouTube, 20 & \textbf{+13.5} {\fontsize{6.3}{7}\selectfont [11.0, 15.4]} & \textbf{+3.9} {\fontsize{6.3}{7}\selectfont [2.2, 5.0]} & \textbf{+7.5} {\fontsize{6.3}{7}\selectfont [5.5, 9.4]} & \textbf{+5.6} {\fontsize{6.3}{7}\selectfont [4.0, 7.5]} \\
FERET & \textbf{+31.8} {\fontsize{6.3}{7}\selectfont [28.0, 34.8]} & \textbf{+7.3} {\fontsize{6.3}{7}\selectfont [4.8, 9.1]} & \textbf{+6.2} {\fontsize{6.3}{7}\selectfont [3.5, 8.6]} & \textbf{+2.7} {\fontsize{6.3}{7}\selectfont [0.1, 5.2]} \\
SCface & \textbf{+16.8} {\fontsize{6.3}{7}\selectfont [12.9, 20.8]} & \textbf{+1.7} {\fontsize{6.3}{7}\selectfont [0.7, 3.0]} & \textbf{+2.5} {\fontsize{6.3}{7}\selectfont [0.7, 4.2]} & +1.7 {\fontsize{6.3}{7}\selectfont [$-$0.2, 3.8]} \\
CCTV & \textbf{+18.0} {\fontsize{6.3}{7}\selectfont [13.5, 21.8]} & \textbf{+5.8} {\fontsize{6.3}{7}\selectfont [3.7, 7.9]} & \textbf{+13.1} {\fontsize{6.3}{7}\selectfont [9.4, 17.8]} & \textbf{+12.6} {\fontsize{6.3}{7}\selectfont [8.6, 17.3]} \\
CCTV, 24 & \textbf{+11.2} {\fontsize{6.3}{7}\selectfont [8.8, 13.2]} & \textbf{+4.8} {\fontsize{6.3}{7}\selectfont [3.0, 6.5]} & \textbf{+18.8} {\fontsize{6.3}{7}\selectfont [15.4, 21.8]} & \textbf{+17.1} {\fontsize{6.3}{7}\selectfont [13.6, 20.2]} \\
small clean & \textbf{+5.5} {\fontsize{6.3}{7}\selectfont [1.6, 7.9]} & \textbf{+4.1} {\fontsize{6.3}{7}\selectfont [0.8, 6.3]} & \textbf{+12.1} {\fontsize{6.3}{7}\selectfont [8.0, 14.8]} & \textbf{+10.7} {\fontsize{6.3}{7}\selectfont [7.5, 13.1]} \\
\midrule
mean & \textbf{+17.0} {\fontsize{6.3}{7}\selectfont [15.4, 17.8]} & \textbf{+4.4} {\fontsize{6.3}{7}\selectfont [3.6, 5.0]} & \textbf{+9.9} {\fontsize{6.3}{7}\selectfont [8.8, 11.1]} & \textbf{+8.5} {\fontsize{6.3}{7}\selectfont [7.3, 9.6]} \\
mean of 5 data sets & \textbf{+18.5} {\fontsize{6.3}{7}\selectfont [16.7, 19.3]} & \textbf{+4.5} {\fontsize{6.3}{7}\selectfont [3.6, 5.0]} & \textbf{+8.8} {\fontsize{6.3}{7}\selectfont [7.7, 9.7]} & \textbf{+7.2} {\fontsize{6.3}{7}\selectfont [6.2, 8.2]} \\
\bottomrule
\end{tabularx}
\end{table}

\textbf{Against direct matching.} Fusion finds more people on all eight sets, 5.5 to 31.8 points at the same FPIR (Tables 1 and 2). On faces reduced to 24 px it raises TPIR at 1\% FPIR from 22\% to 50\% on PIPA and from 20\% to 32\% on YouTube Faces. Most PIPA probes come from the album of the enrolled photo; for the others TPIR rises from 9\% to 24\% (Table 4). On native surveillance images at 5\% FPIR it raises TPIR from 81\% to 98\% on SCface and from 54\% to 72\% on CVBL-CCTV. The CVBL-CCTV test at 24 px starts from larger faces of other people, so its values cannot be compared with the native ones. PIPA faces that are small in the published photo, without added damage, gain least, 5.5 points. Those at most 24 px wide gain more: TPIR rises from 44\% to 52\%, +8.3 [3.5, 12.2] points (Table S94). Figure 3 shows the gain over the whole range of FPIR.

\begin{figure*}[t]
\centering
\includegraphics[width=\textwidth]{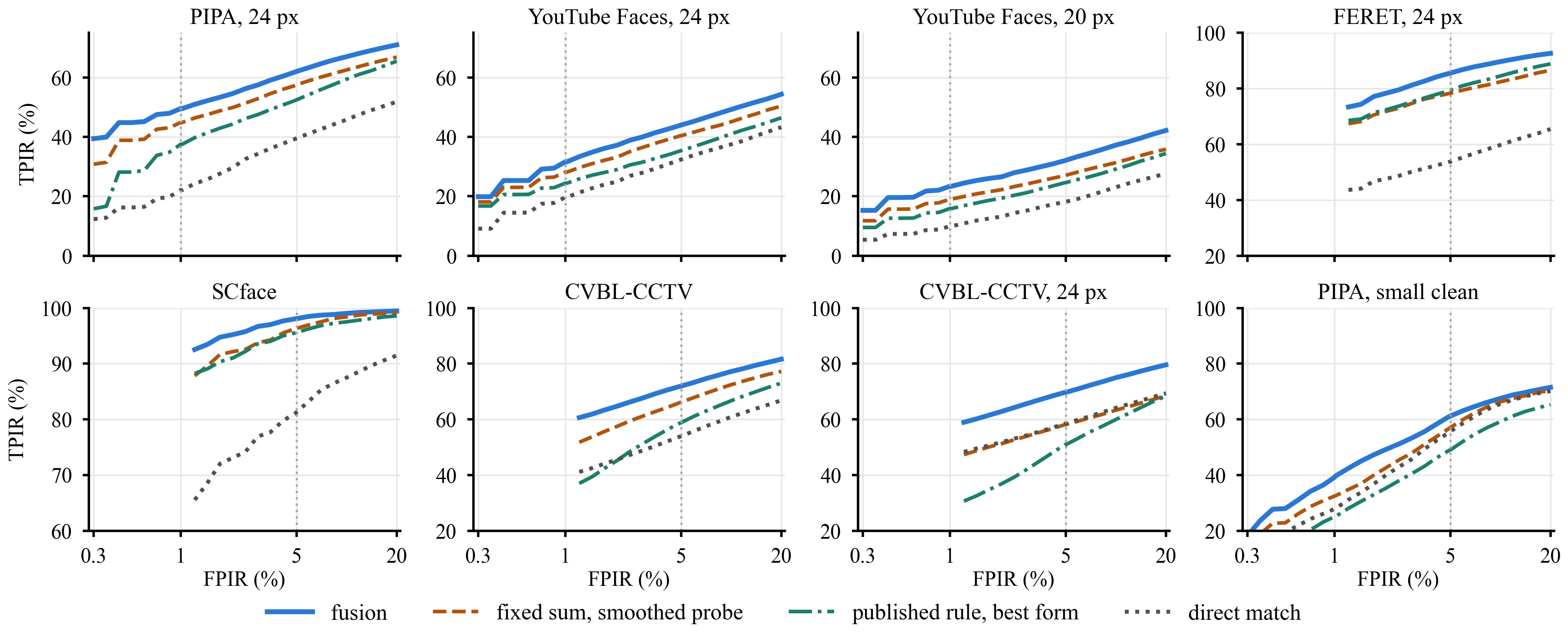}
\caption{Figure 3. People identified against strangers accepted, mean of three matchers and ten held-out halves. Dotted line: the FPIR of Table 1. The vertical ranges differ. At 0.3\% FPIR about one stranger per watchlist sets the threshold.}
\end{figure*}

\textbf{Against the closest published method.} The rule of \cite{mim} was designed for searches in which the person is always enrolled. Its super-resolution network, which we had to train ourselves, lowers TPIR in all fifteen tests (Table S71), so we use the rule without the network and add the OSDFace score with equal weight. This is its best form without our correction, and the form meant by \emph{published rule} below. It is also a part of the fusion, so the equal sum and the weights of \cite{zhengLate} are the sharper test of the learned step. Fusion finds +9.9 [8.8, 11.1] points more on average, clearly more on all eight sets. On small clean photos and on CVBL-CCTV at 24 px the rule stays below direct matching, with or without our correction. It relies on blurred copies, which alone find only 10\% and 26\% of the people there, probably because the copies are blurrier than these faces. Part of the gain of the fusion comes from the correction, which the published rule lacks. With our correction added to the rule, the gain is still +7.8 [6.7, 8.8] points, clear on all eight sets. Over the strongest simple way to combine all parts, described below, it is 2.3.

\textbf{It carries over to new data sets.} Learned only on other data sets, fusion keeps most of the gain: +8.5 [7.3, 9.6] points over the published rule, ahead on all eight sets and clearly on seven, and +15.6 [14.0, 16.3] over direct matching, clear on all eight. The weights can thus be learned once and used on a new camera. The correction still needs blurry faces of strangers from that camera.

\textbf{Against fixed and known rules.} The better \emph{fixed sum} of corrected, blurred-copy and restored scores in each set is 4.4 points behind on average. With the same parts as the fusion, an equal sum is 2.7 points behind, clearly on five sets, and the weights per probe of \cite{alamRank} and \cite{zhengLate} 3.2 and 2.3 (Table S80). An equal sum of corrected scores is therefore a good default where no known people are at hand: the fusion learned on other data sets is +1.2 [0.6, 1.7] points ahead of it and +0.9 [0.3, 1.4] ahead of the weights of \cite{zhengLate}, clearly on three sets each, PIPA and the two of CVBL-CCTV, and nowhere clearly behind.

\subsection{Harder faces and a matcher for low resolution}

\begin{table*}[t]
\centering
\small\setlength{\tabcolsep}{3pt}%
\caption{Table 4. Harder faces, and a matcher trained for low resolution. TPIR and gains as in Tables 1 and 2, at 1\% FPIR on PIPA and 5\% on the others. Damaged: native camera faces with added blur, noise, lower contrast and compression of random strength; here the fusion works without the published rule. Tighter cut: camera faces cut 1.2 times closer. Other albums: the 484 PIPA probes that come from another album than the enrolled photo. Rows without PETALface: mean of three matchers. Published rule: with PETALface the better of its forms with and without our correction; --: not run.}
\begin{tabularx}{\textwidth}{>{\hsize=1.5\hsize\raggedright\arraybackslash}X *{4}{>{\hsize=0.65\hsize\centering\arraybackslash}X} *{3}{>{\hsize=1.3\hsize\centering\arraybackslash}X}}
\toprule
condition & direct match & published rule & fixed sum & fusion & over direct match & over published rule & over fixed sum \\
\midrule
SCface, damaged & 46.0 & -- & 74.9 & 79.1 & \textbf{+33.1} {\fontsize{6.3}{7}\selectfont [26.9, 37.7]} & -- & \textbf{+4.2} {\fontsize{6.3}{7}\selectfont [1.1, 6.5]} \\
CVBL-CCTV, damaged & 10.8 & -- & 17.7 & 22.0 & \textbf{+11.2} {\fontsize{6.3}{7}\selectfont [9.2, 13.4]} & -- & \textbf{+4.3} {\fontsize{6.3}{7}\selectfont [3.1, 5.3]} \\
CVBL-CCTV, tighter cut & 58.4 & 58.6 & 69.3 & 73.7 & \textbf{+15.3} {\fontsize{6.3}{7}\selectfont [10.8, 18.7]} & \textbf{+15.2} {\fontsize{6.3}{7}\selectfont [10.6, 19.6]} & \textbf{+4.4} {\fontsize{6.3}{7}\selectfont [2.1, 6.5]} \\
PIPA, other albums & 9.4 & 14.1 & 21.1 & 24.2 & \textbf{+14.7} {\fontsize{6.3}{7}\selectfont [10.2, 19.2]} & \textbf{+10.0} {\fontsize{6.3}{7}\selectfont [6.5, 14.7]} & \textbf{+3.1} {\fontsize{6.3}{7}\selectfont [1.4, 5.6]} \\
PETALface, PIPA & 20.1 & 43.2 & 43.6 & 50.1 & \textbf{+30.0} {\fontsize{6.3}{7}\selectfont [26.6, 33.2]} & \textbf{+6.9} {\fontsize{6.3}{7}\selectfont [3.3, 9.8]} & \textbf{+6.5} {\fontsize{6.3}{7}\selectfont [4.1, 9.3]} \\
PETALface, SCface & 78.0 & 95.2 & 96.0 & 95.8 & \textbf{+17.9} {\fontsize{6.3}{7}\selectfont [12.9, 21.7]} & +0.6 {\fontsize{6.3}{7}\selectfont [$-$1.4, 4.4]} & $-$0.2 {\fontsize{6.3}{7}\selectfont [$-$1.8, 1.5]} \\
PETALface, CVBL-CCTV & 17.0 & 33.0 & 33.0 & 41.2 & \textbf{+24.2} {\fontsize{6.3}{7}\selectfont [19.0, 28.8]} & \textbf{+8.3} {\fontsize{6.3}{7}\selectfont [5.1, 11.5]} & \textbf{+8.2} {\fontsize{6.3}{7}\selectfont [4.8, 11.7]} \\
PETALface, CVBL-CCTV, tighter cut & 28.1 & 41.3 & 42.2 & 48.0 & \textbf{+19.9} {\fontsize{6.3}{7}\selectfont [14.1, 25.2]} & \textbf{+6.7} {\fontsize{6.3}{7}\selectfont [2.6, 9.5]} & \textbf{+5.8} {\fontsize{6.3}{7}\selectfont [2.1, 9.0]} \\
\bottomrule
\end{tabularx}
\end{table*}

Table 4 repeats the comparison under harder conditions. \textbf{Damaged camera faces.} Blur, noise, low contrast and compression of random strength, added to the native faces, lower direct matching to 46\% on SCface and 11\% on CVBL-CCTV. Fusion finds 4.0 and 3.9 points more than the same parts with one fixed learned weight each, both clear (Table S92). 

\textbf{Cut of the camera faces.} CVBL-CCTV comes without landmarks, so one fixed cut serves all its pictures. Of six cuts, 0.8 to 1.2 times as close, the closest helps direct matching with ArcFace and PETALface most. It raises direct matching from 54\% to 58\% and, with PETALface, from 17\% to 28\%. The fusion rises as well and stays clearly ahead of every other method in the table, by 15.3 points over direct matching instead of 18.0. Tables 1 and 2 use the looser cut; a cut closer than 1.2 was not tried. 

\textbf{Other albums.} PIPA probes that share no album with the enrolled photo are much harder for every method, and the fusion stays ahead. 

\textbf{A matcher trained for low resolution.} PETALface \cite{petalface}, a transformer trained on large clear sets and tuned on tiny faces, gains from the fusion on all three sets where it was run. The gain over the published rule is clear on PIPA and CVBL-CCTV. On SCface every good combination finds about 95\%, and the two are level. The published rule was not run on the damaged faces, so the fusion works without it there and that comparison is open.

\subsection{Where the gain comes from}

\begin{table}[t]
\centering
\small\setlength{\tabcolsep}{3pt}%
\caption{Table 3. What the fusion loses, in points of TPIR, when parts are left out and the weights are learned again. Mean over the sets that have the part, with 95\% interval, and the number of sets with a clear loss. All faces, and unsettled faces only (defined in the text). Each set: Table S82.}
\begin{tabularx}{\linewidth}{>{\hsize=1.3\hsize\raggedright\arraybackslash}X *{2}{>{\hsize=1.15\hsize\centering\arraybackslash}X >{\hsize=0.7\hsize\centering\arraybackslash}X}}
\toprule
left out & all faces & clear loss & unsettled & clear loss \\
\midrule
copies and published rule & \textbf{+6.0} {\fontsize{6.3}{7}\selectfont [5.2, 6.6]} & 7 of 8 & \textbf{+10.8} {\fontsize{6.3}{7}\selectfont [9.7, 12.2]} & 7 of 8 \\
all corrected scores & \textbf{+2.7} {\fontsize{6.3}{7}\selectfont [2.0, 3.3]} & 7 of 8 & \textbf{+4.2} {\fontsize{6.3}{7}\selectfont [3.4, 5.0]} & 7 of 8 \\
the published rule & \textbf{+1.5} {\fontsize{6.3}{7}\selectfont [1.2, 1.8]} & 6 of 8 & \textbf{+2.3} {\fontsize{6.3}{7}\selectfont [1.7, 2.8]} & 5 of 8 \\
blurred copies & +0.4 {\fontsize{6.3}{7}\selectfont [0.0, 0.6]} & 1 of 8 & \textbf{+0.9} {\fontsize{6.3}{7}\selectfont [0.5, 1.4]} & 3 of 8 \\
restoration & \textbf{+1.8} {\fontsize{6.3}{7}\selectfont [1.3, 2.1]} & 6 of 8 & \textbf{+2.8} {\fontsize{6.3}{7}\selectfont [2.2, 3.3]} & 6 of 8 \\
smoothing & +0.2 {\fontsize{6.3}{7}\selectfont [0.0, 0.4]} & 0 of 7 & +0.4 {\fontsize{6.3}{7}\selectfont [0.0, 0.8]} & 0 of 7 \\
direct score & +0.2 {\fontsize{6.3}{7}\selectfont [0.0, 0.5]} & 0 of 8 & $-$0.1 {\fontsize{6.3}{7}\selectfont [$-$0.3, 0.1]} & 0 of 8 \\
trust per face & \textbf{+1.4} {\fontsize{6.3}{7}\selectfont [0.7, 1.8]} & 3 of 8 & \textbf{+2.3} {\fontsize{6.3}{7}\selectfont [1.5, 2.9]} & 3 of 8 \\
\bottomrule
\end{tabularx}
\end{table}

\textbf{Unsettled faces.} Many probes are easy, and every method finds them. We therefore look separately at \emph{unsettled} faces, whose direct score stays below the threshold of direct matching. This filter needs no names and treats strangers the same way. 17 to 89\% of the enrolled probes are unsettled. Among them, with a new threshold for every method, fusion finds +30.2 [28.3, 31.6] points more than direct matching and +12.1 [10.7, 13.4] more than the published rule, clear on all eight sets (Table S83). The fusion should nevertheless score every face. Accepting strong direct matches first, and fusing only the rest, finds 4.6 points fewer at the same total FPIR, because the direct score then uses up half of the allowed false matches, although it separates known people from strangers less well than the fusion.

\textbf{What each part adds.} Table 3 leaves out parts and learns the weights again. Blurred versions of the enrolled photos matter most: without any of them, in the copies and in the published rule, the fusion loses 6.0 points. Either of the two can partly stand in for the other, so leaving out only the published rule costs 1.5 points and only the copies 0.4. The score correction is worth 2.7 points and restoration 1.8, most on YouTube Faces at 20 px (4.3) and PIPA at 24 px (2.8). Smoothing adds 0.2. The uncorrected direct score adds nothing clear once its corrected form is present.

\textbf{Trust per face.} Compared with one fixed weight per score, trust judged for each face adds +1.4 [0.7, 1.8] points on all faces and +2.3 [1.5, 2.9] on unsettled ones. With weights from other data sets it still adds +1.5 [0.9, 1.8] and +2.6 [1.6, 3.3], clearly on PIPA, on both sets of CVBL-CCTV and on small clean photos, and nowhere clearly less (Table S92). The combination of parts is thus the main source of the gain, and trust a refinement that carries over to new data.

\textbf{What still fails.} On PIPA and YouTube Faces we matched the clear originals of the same probes, with ArcFace and AdaFace. From these, 84\% to 93\% of the enrolled probes are found. Between 43\% and 61\% of all enrolled probes are found when clear but missed when small, and 7\% to 16\% are missed in both (Table S91). The main limit is thus the information that the small face has lost. Better weights would add little: learned on the test people themselves, the fusion finds only 0.6 to 1.1 points more.

\subsection{Thresholds and stability}

\textbf{A threshold set in advance holds for new people.} We set one threshold of the fusion for all watchlists of a set, on strangers of the learning half, and apply it unchanged to the other half. At a target of 1\% it accepts 0.9 to 1.0\% of the strangers there, and at a target of 5\% 4.5 to 4.9\%, as means over the matchers, while TPIR stays within 1.5 points of Table 1. A threshold from other data sets is less reliable: it accepts 0.4 to 0.9\% and 2.8 to 11.4\% (Table S84). The weights can come from elsewhere, but the threshold should be set on strangers from the cameras in use.

\textbf{Strict separation.} When the correction and the weights use only strangers of the learning half, the gain hardly changes: +16.7 [15.1, 17.5] points over direct matching and +9.6 [8.4, 10.8] over the published rule, clear on all eight sets. When the weights are also learned again in every resample of people, the gains are +16.1 [14.7, 17.3] and +9.3 [8.0, 10.5]. The first stays clear on all eight sets, the second on all but SCface. The correction needs suitable faces: taken from another data set with clearly different damage, they can lower TPIR (Table S21). One threshold for all watchlists of a set, instead of one each, changes the TPIR of the fusion by less than 2 points. Tables S90 and S92 list all checks.

\textbf{The steps one by one.} Section A of the supplement tests the steps of the fixed sum separately, with a second kind of damage, a longer watchlist and four restorers.

\section{Use and limits}\label{scope}

\textbf{How to use the fusion.}
\begin{enumerate}
\item \emph{Collect known faces} from the target cameras: blurry faces of at least 100 people known not to be enrolled, for the correction and the threshold, and a list of decoy photos taken like the enrolled ones.
\item \emph{Take the released weights,} or learn them on known people from these cameras.
\item \emph{Score every probe} with all parts, and accept the best candidate if it reaches the threshold set on the known strangers.
\item \emph{Check the false match rate} on other known strangers before use, and show the examiner the unrestored probe.
\end{enumerate}

\textbf{How to use a match.} A match is a lead for further investigation, not proof of identity. A restored face contains invented detail, and after guided restoration also detail from the candidate's own photo,
so it must not be presented as independent evidence.

The fusion was tested at 20 to 24 px under one kind of simulated degradation, on camera faces with added damage, on native SCface faces about 32 px wide, on CVBL-CCTV faces about 35 px wide and shrunk to 24 px, and on small PIPA photos, on watchlists of 40 to 400 people, with one run of the restoration noise. Native faces near 20 px with clear enrolled photos come only from albums here (PIPA, without added damage); the camera faces of that size were reduced from larger ones. IJB-S \cite{ijbs} pairs surveillance faces with clear photos and is not used here.

Manufactured matches are not spread evenly over people. Guided restoration by ReF-LDM makes more of them for strangers aged 60 or older (Tables S44 and S62). The fusion, measured on YouTube Faces at 24 and 20 px with three matchers (Tables S86 and S87), helps men and women and all three age groups, but it widens the gap between men and women. At 1\% FPIR it finds 12.0 to 19.2 points fewer enrolled women than men, against 6.0 to 17.8 for direct matching, and 14.7 to 20.1 points more people aged 60 or older than under 40, against 5.3 to 18.3. The rates of accepted strangers differ clearly between these groups in two of 24 comparisons, by at most 3.3 points. Error rates should be measured per group before use.

All experiments use
existing data sets under their research terms and public pretrained models. The fusion with its weights, and GuideCheck for guided restoration, are released as an open toolkit that works with any matcher and restorer (\url{https://github.com/ApartsinProjects/guidecheck}). The scripts, analysis outputs and the per-probe scores of YouTube Faces are deposited at Zenodo
(\url{https://doi.org/10.5281/zenodo.24817183}). Face images and embeddings are not redistributed beyond the illustrative
YouTube Faces frames of the figures.  For PIPA, FERET, SCface and CVBL-CCTV only pooled results are shared.

\section{Conclusion}\label{conclusion}

A face about 20 pixels wide is usually rejected, yet some of these faces can be identified. The two usual remedies do not achieve this alone: with strangers present, a restored face and blurred copies of the enrolled photos each find fewer people than direct matching on most sets. Because they fail on different faces, they are useful together. Fusing them with direct matching, score correction and a published rule finds clearly more people on all eight sets of probes, and more than the published rule on all of them.

The fusion is small. It changes no network, needs one clear photo per person, and keeps most of its gain when its weights come from other data sets. What it does need is blurry faces of strangers from cameras like the one in use. Most of the gain comes from combining corrected parts that fail on different faces, and an equal sum of them is a good default. Judging the trust in each part for each face adds a smaller gain, larger on the faces that direct matching leaves unsettled.

Restoration guided by a candidate's photo should stay out of the decision unless decoys pass through the same steps, because it makes strangers look like the candidate.

At 1\% FPIR, at least half of the PIPA and YouTube faces reduced to 24 px still stay unidentified. Several frames of the same person, where they exist, would be a natural next part of the fusion.

\section*{Acknowledgment}
Portions of the research in this paper use the FERET database of facial images collected under the FERET program, sponsored by the DOD Counterdrug Technology Development Program Office.

Portions of the research in this paper use the SCface database of facial images. Credit is hereby given to the University of Zagreb, Faculty of Electrical Engineering and Computing for providing the database of facial images. The ChokePoint dataset was provided by NICTA (National ICT Australia).
\sloppy

\end{document}